\documentclass[sigconf,nonacm]{acmart}
\AtBeginDocument{%
  }

\begin{document}

\title{Robomorphic by Design: Measuring and Decomposing\\ Robot-like Design from Rankings Across 201 Robots}

\author{Nathaniel Dennler}
\affiliation{%
  \institution{MIT CSAIL}
  \city{Cambridge}
  \country{USA}}
\email{dennler@mit.edu}

\author{Andreea Bobu}
\affiliation{%
  \institution{MIT CSAIL}
  \city{Cambridge}
  \country{USA}
}
\email{abobu@mit.edu}

\author{Filipa Correia}
\affiliation{%
 \institution{Interactive Technologies Institute \& INESC-ID, Universidade de Lisboa}
 \city{Lisbon}
 \country{Portugal}
 }
 \email{filipacorreia@tecnico.ulisboa.pt}


\renewcommand{\shortauthors}{Dennler, Bobu, and Correia}

\begin{abstract}
Robot morphology shapes how people perceive, relate to, and interact with robots, yet most systematic research on design-driven perception has focused on human-likeness. This paper presents the first systematic investigation of robot-likeness in robot design. 
We conducted an online user study (N=248) in which participants evaluated 201 robots along four perceptual axes (i.e., robot-likeness, human-likeness, animal-likeness, and machine-likeness), and computed rank-based scores for each robot on each axis to establish a measure of robot-likeness alongside the other three. We show that these rank-derived scores are valid and reliable, and that robot-likeness is a distinct construct from human-, animal-, and machine-likeness. It is the strongest predictor of perceived competence and is positively associated with likeability. We further link robot-likeness to concrete design features, such as hard or plastic exteriors and articulated bodies, and release these results as the RObot-like MOrphology (ROMO) dataset, a public resource to further study robot-likeness. This work aims to define and measure robot-likeness as a new dimension of robot morphology. The ROMO dataset, code, and an interactive data explorer are available on \href{https://ndennler.github.io/ROMO-Dataset/}{\textcolor{cyan!55!black}{this project page}}.
\end{abstract}



\received{18 September 2026}

\maketitle

\section{Introduction}

\begin{figure}[t]
    \includegraphics[width=\linewidth,alt={A row of seven robot photos arranged from least to most robot-like, with numeric robot-likeness scores below each: Geminoid DK (0), Kiwi (25), UR5 (45), Moxie (57), Kirobo (65), Kobian (82), Toro (100). An arrow beneath the row labels the left end 'Least Robot-like' and the right end 'Most Robot-like'.}]{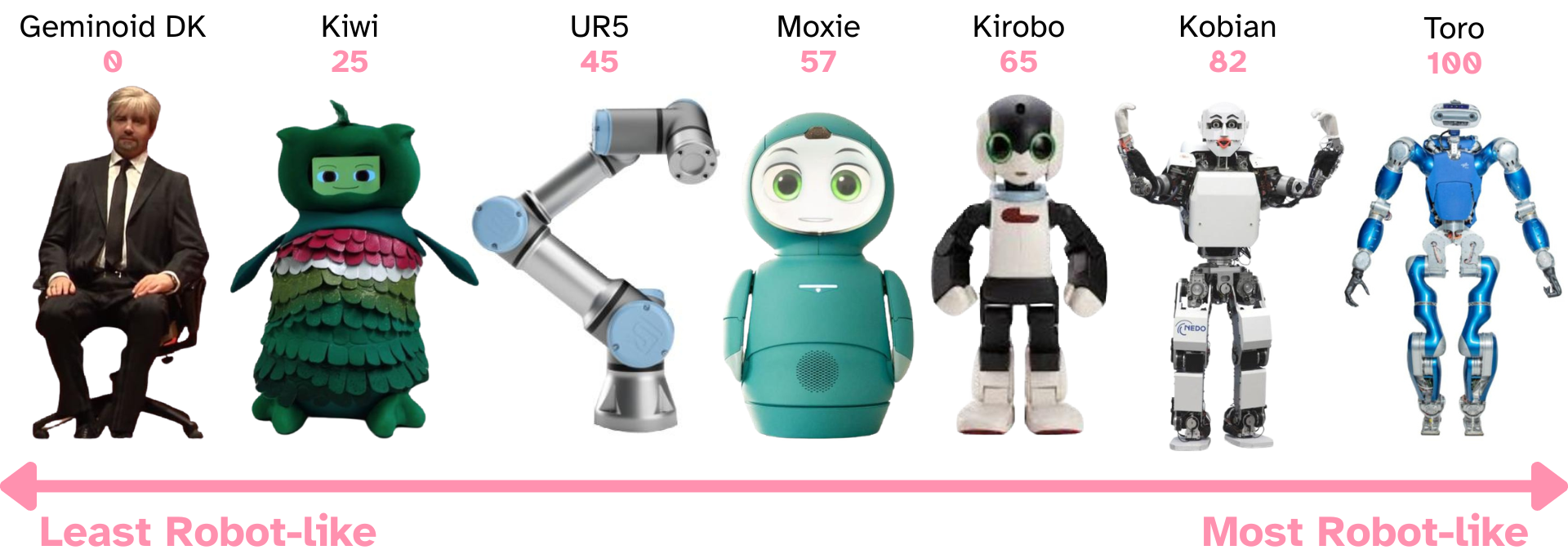}
    \caption{Our continuous robot-likeness scores calculated from rankings. Scores represent the relative robot-likeness of each robot, with 0 and 100 corresponding to the least and most robot-like images in our dataset.}
    \vspace{-1em}
    \label{fig:front-figure}
\end{figure}

Robot-likeness is a central notion in recent theoretical works proposing robomorphism (i.e., the attribution of robot-like characteristics to other entities \cite{schouten2022robomorphism, correia2024more}). Yet the term remains conceptually unresolved: it is sometimes used simply as the inverse of human-likeness \cite{eyssel2012activating,driggs2016communicating,bartneck2008like,stafford2014older}, and at other times used interchangeably with "machine-likeness" or "mechanical-likeness" \cite{castro2016effects,parenti2023human}. Earlier empirical work, however, suggests that robot-likeness and machine-likeness are distinct \cite{schaefer2012robots}, indicating that robot-likeness may be a separate perceptual construct rather than a residual label for "not human" or "mechanical." Building directly on this ambiguity, Correia et al. proposed a design space to describe robot-like traits \cite{correia2026untangling}, establishing robot-likeness as a definable and structured construct. However, it addressed robot-likeness broadly, without examining it in the specific context of robots' own design.

Precisely defining robot-likeness matters for robot design because a robot's embodiment and specific design features shape the expectations people form, how they choose to interact with it, and ultimately if they will adopt that robot \cite{fong2003survey,phillips2018human,voges2024human}. Even subtle variations in morphology produce markedly different social and emotional responses \cite{terziouglu2020designing,bradwell2021morphology,collyer2024s}. Robots are commonly described along a small set of design heuristics (e.g., anthropomorphic, zoomorphic, mechanomorphic, and biomorphic), and broader efforts have begun to map robots' morphological design space systematically onto such groupings \cite{dennler2023design,kunold2023not}. Yet among these heuristics, only human-likeness has received a fully systematic understanding of what makes a robot look human-like \cite{phillips2018human,kalegina2018characterizing}. Limited systematic understanding exists for other design heuristics, such as robot-likeness.

The current paper addresses this gap, by providing the first systematic exploration of robot-likeness specifically in the context of robots' morphological and design features. Specifically, we investigate the following research questions: (1) What is robot-like design? (2) How do we measure the robot-likeness of a robot's design? (3) How do existing robots vary in the perceived level of robot-likeness? (4) What are the perceptual qualities associated with robot-like design?

To answer these questions, we conducted an online study in which a large sample of participants evaluated a broad set of real-world robots along four perceptual axes: robot-likeness, human-likeness, animal-likeness, and machine-likeness. From these ratings, we derived a measure of robot-likeness (see Figure~\ref{fig:front-figure}) alongside the other three axes, and show that it is valid, reliable, and distinct from the other axes: it is the strongest predictor of perceived competence, and positively predicts likeability. We link these perceptual scores to concrete design features, such as hard or plastic exteriors and articulated bodies, and release the resulting resource as the ROMO database.
These results allow us to characterize robot-likeness as a measurable dimension of robot design with implications on people's expectations of robots.

\section{Related Work}
\subsection{Robot Appearance and Social Perceptions}
A recurring methodological paradigm has emerged for studying robot appearance at scale. Researchers assemble large image-based stimulus sets of real-world robots, code the presence of specific design features to find well-defined clusters of embodiments, and then relate those features to perceptual judgments.

Phillips et al.~\cite{phillips2018human} used this pipeline to establish a human-likeness measure by creating the ABOT Database. A Principal Components Analysis reduced ratings of 200 anthropomorphic robots to four dimensions of human-like appearance (i.e., Surface Look, Body-Manipulators, Facial Features, and Mechanical Locomotion), ultimately yielding a public tool that predicts how human-like a new robot design will be perceived. 

Subsequent works extended this methodology to understand multidimensional perceptual constructs beyond anthropomorphism. Kalegina et al.~\cite{kalegina2018characterizing}, coded 157 screen-rendered robot faces across 76 dimensions, linking specific facial features to their attributed social characteristics based on the Godspeed Scale. Dennler et al.~\cite{dennler2023design} assembled the MUFaSAA dataset of 166 socially interactive robots, and ran three studies to measure elicited design metaphors, social perceptions, and functional expectations. They found, for example, that the presence of a mouth was relevant to warmth, while height was relevant to perceived competence, and that robots grouped by metaphor type (anthropomorphic, zoomorphic or mechanical) differed in perceived social and functional expectations.

Rather than grouping robots primarily by their design features, other works have examined robot similarity through holistic perceptual characteristics.
Kunold et al.~\cite{kunold2023not} drew their stimuli from ABOT and ran two picture-based studies, showing that robots with similar morphological features cluster along their perceived capabilities, which in turn explain acceptance and social attributes. Reeves et al.~\cite{reeves2020social} similarly coded 342 social robots on 21 attributes and partitioned them by position in the warmth--competence space of the Stereotype Content Model rather than by their design features; mobility and surface textures best predicted competence, while age, mobility, and the \emph{absence} of mechanical features best predicted warmth. In both cases, groupings were derived from how robots were perceived rather than from how they were built.

However, two lines of work indicate that this analysis method does not always transfer straightforwardly beyond human-likeness. Löffler et al.~\cite{loffler2020uncanny} adapted the ABOT approach to zoomorphic robots, surveying 235 participants on the animal-likeness of 140 robots and identifying three predictor classes (i.e., surface, facial, and animal-specific properties), then having 187 participants rate likeability of 53 robots, revealing a U-shaped relation where robots high or low in animal likeness were preferred over mixed ones. Only seven of the ABOT database features applied to animal-like robots, with twenty features newly introduced or translated into animal-specific equivalents. Addressing this limitation, Ringe et al.~\cite{ringe2025metamorph} argue that detailed appearance accounts have focused almost exclusively on anthropomorphic features, and propose METAMORPH, a taxonomy synthesised over 222 robots from the IEEE Robots Guide. METAMORPH describes morphological subdivisions, their descriptors (i.e., including the degree to which a part resembles its human, animal, or technical equivalent) and compositional relationships, enabling visual distance to be computed via graph edit distance. Together, these works show that feature schemes derived for one design paradigm do not always transfer to another, and that describing robots outside the anthropomorphic frame requires researchers to develop new features.

This body of work establishes both the feasibility of analyzing existing robots to create generalizable insights and the value of these resulting analyses as design tools.
Yet existing approaches largely operate within prespecified perceptual axes, limiting their ability to systematically explore new dimensions of robot perception. Our work addresses this gap by providing a ranking-based methodology that characterizes new perceptual axes, such as robot-likeness, and identifies the design features that define these axes.
Unlike prior work that typically relies on independent ratings of prespecified constructs, our ranking-based approach estimates a comparative perceptual ordering, allowing new perceptual axes to be measured before their scale endpoints are well established.

\subsection{Robot-likeness and Robomorphism}
Works that aim to describe robot-likeness are nascent and are conceptually less unified. Schaefer, Billings, and Hancock~\cite{schaefer2012robots} asked participants to view images of robots drawn from several application domains and to rate each image separately on the extent to which they perceived the entity as a machine and as a robot. This study found two key results: first, participants' machine and robot ratings diverged systematically, indicating that the two labels are not applied interchangeably even to the same image; second, images exhibiting more anthropomorphic properties were perceived as \emph{more} robotic. Together these results indicate that relationship between robot-likeness, machine-likeness, and human-likeness is not well-described by a single bipolar dimension.

More recently, robomorphism has been introduced as a theoretical paradigm for understanding the attribution of robot-like traits, with two formulations differing primarily in what is being described as robot-like.
Schouten et al.~\cite{schouten2022robomorphism} denoted robomorphism as the projection of robotlike qualities onto humans specifically, framed as a counterpart to dehumanization, whereas the more recent formulation shifts from an anthropocentric framing to a more-than-human view in which the target need not be human at all \cite{correia2024more}. An important consideration upon these recent proposals is that, regardless of the target of attribution, both formulations consider the property of robot-likeness to be a central component and thereby call for further specification and disentanglement of its meaning.

Correia et al.~\cite{correia2026untangling} subsequently conducted the first systematic empirical study of robotlike traits. Using an iterative two-phase approach, with two focus group sessions (N = 10) and an online survey (N = 100), they gathered robomorphic traits and proposed a framework to analyze these traits. The validated design space categorizes robotlike traits into features, actions, affordances, and qualities. The design space characterises robot-like traits in the three dimensions of standardization, uniqueness and subjectivity. 

Our work builds on previous formulations of robomorphism by measuring robot-likeness in the domain of robot design. We further show how computing a robot-likeness score is an explanatory measurement for understanding what people expect from robot designs.
\section{Method}

Our methodological goal is to estimate a continuous parameter, i.e., human-likeness, animal-likeness, machine-likeness, or robot-likeness, that reflects a general perception of a robot's design from human-provided ranking data. To achieve this goal, our study examines four perceptual axes to understand user expectations of robot designs: (1)~\textbf{\textit{Human-likeness}}, (2)~\textbf{\textit{Animal-likeness}}, (3)~\textbf{\textit{Machine-likeness}}, and (4)~\textbf{\textit{Robot-likeness}}.

\subsection{Robot Dataset Collection}
We used a dataset of 201 images of existing robot designs that we refer to as the Robot-like Morphology (ROMO) dataset\footnote{The ROMO dataset is publicly available at \href{https://github.com/ndennler/ROMO-Dataset}{https://github.com/ndennler/ROMO-Dataset}.}. 
Because perceptions of robot-likeness may differ for robots with fewer social affordances, the ROMO dataset augmented the 166 socially interactive robots~\cite{fong2003survey} from the MUFaSAA dataset~\cite{dennler2023design} with an additional 35 robots from the IEEE Robots Guide~\cite{robotsguide}. The additional robots were added in June 2026 to include robots outside of the socially interactive robot definition, such as autonomous vehicles, quadrupeds, and humanoids designed for tasks such as warehouse automation. The final selection was informed by researcher judgment and budgetary constraints.

\subsection{Online User Study}\label{sec:user_study}

We conducted an online user study (N=248) to collect rankings from a general population according to the axes of Human-likeness, Animal-likeness, Machine-likeness, and Robot-likeness for all robots in the ROMO dataset. Each robot was rated on average by 22 participants, and a sensitivity analysis ($\beta$=.2, $\alpha$=.05) showed that we were powered to detect medium effects.

\begin{figure}[t]
    \centering
    \includegraphics[width=\linewidth,alt={Screenshot of the study's web interface. The instruction reads 'Drag each robot onto the spectrum to indicate how human-like it appears to you.' Above, a grid of small robot thumbnails (including a home security camera-style robot, a spherical robot, a robotic arm, a drone, a humanoid robot, a self-driving car, and a white ovoid robot) sits above a horizontal spectrum bar labeled 'Least human-like' on the left and 'Most human-like' on the right, with a robot image being dragged into position on the spectrum.}]{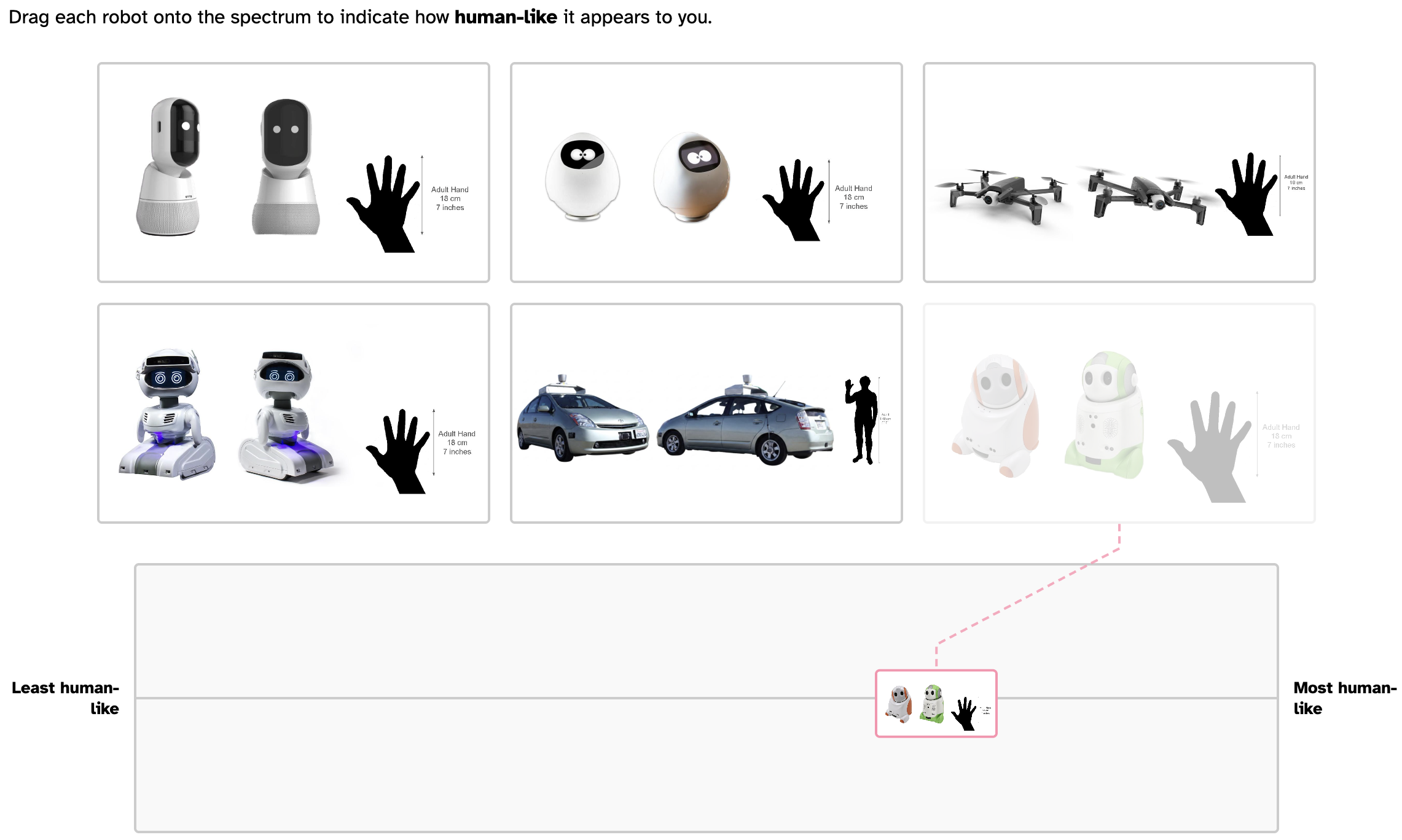}
    \caption{User study interface. Participants ranked images of robots on a continuous axis by dragging images of robots into a spectrum.}
    \label{fig:interface}
    \Description{An image of six different robots with a size reference above a spectrum. The spectrum is labelled least human-like to most human-like with one robot placed on the spectrum.}
    \vspace{-1em}
\end{figure}

\medskip\noindent\textbf{Ranking Mechanism.} Due to the known human biases that occur when using Likert scales, such as central tendency biases or acquiescence biases~\cite{gombolay2016appraisal,schrum2020four}, we elected to use a rank-based procedure to determine user perceptions of robot designs. There are two key benefits of this approach: people are often better at relative perceptual judgements compared to absolute judgments~\cite{kinnear2025comparative,sharif2021effect}, and it mitigates ceiling effects~\cite{mitchell2022examining}, e.g., participants responding that all robots are highly "robot-like". We created a web-based interface inspired by the Spatial Arrangement Method~\cite{goldstone1994efficient} to allow users to rank robot images along an axis, shown in \autoref{fig:interface}. The interface allowed users to click on images to inspect the robot, drag the images onto the spectrum to create a ranking, and rearrange images on the spectrum if they changed their mind. When users hovered over images on the spectrum, a pink line connected the smaller spectrum image to the larger robot image so that participants could quickly identify which robot they were clicking on.     

\medskip\noindent\textbf{Procedure.} After reviewing the consent form, participants completed a short tutorial that described how to use the ranking interface. After the completion of the tutorial, participants sequentially ranked sets of six robots that were randomly sampled from the set of 201 candidate robots we collected. Participants placed each of the six robots on the spectrum by dragging and dropping the images. After participants ranked all six robots, they continued to the next ranking. Participants ranked each set of six robots according to Human-likeness, Animal-likeness, Machine-likeness, and Robot-likeness. This process was repeated across three sets of robots, for a total of 12 ranking trials. We selected the number of robots per set and the number of sets based on pilot testing, with the goal of keeping the study duration to approximately 10 minutes. At the end of the experiment, participants provided their demographic information and ended the survey. 

\medskip\noindent\textbf{Participants.} We collected ranking data from 248 participants who were recruited through the Prolific crowdsourcing platform. Participants were required to be older than 18 years old, have normal or corrected to normal vision, be proficient in English, and achieve a past approval rating of 100\% on the Prolific platform. No participants were excluded from analysis, resulting in 125 women, 119 men, and 6 nonbinary participants with ages that ranged from 19--75 (median 30) years old. Participants were compensated with 1.5 GBP for the approximately 8-minute study. This study was approved by an Institutional Review Board (name withheld for anonymity).

\subsection{Estimating Perceptual Scores}

We aim to convert the rankings collected from participants into a numerical score that describes how robots are distributed along each perceptual axis.

\medskip\noindent\textbf{Formulation.} We posit that each robot has an underlying score $\theta_i \in \mathbb{R}$ that describes the average user perception of robot $\mathcal{R}_i$'s position along a particular perceptual axis, e.g., how human-like, animal-like, machine-like, or robot-like that robot is. 
We model the internal process that converts a robot to a numerical value as a function evaluation of the robot's design, $\phi_\ell:\mathcal{R}\mapsto\mathbb{R}$. This function maps from our set of robots to the numerical position along the given perceptual axis $\ell \in \{$\textit{human-likeness}, \textit{animal-likeness}, \textit{machine-likeness}, \textit{robot-likeness}$\}$. 

A user is presented with a \textit{query} via the interface shown in Fig.~\ref{fig:interface}. The query consists of a set of K robot images to rank, $Q=\{R_1, R_2,\dots,R_K\}$, where each robot is drawn from the set of all robots we collected, $\mathcal{R}$.  
We observe rankings from users who noisily order each robot according to the underlying score $\phi_\ell(R_i) = \theta_i$. 
The user provides a ranked tuple $\tilde{Q} = (R_{\sigma_1}, R_{\sigma_2}, \dots, R_{\sigma_K})$, where $R_{\sigma_j}$ denotes the robot that has the $j$-th highest value along the particular perceptual axis (i.e., $R_{\sigma_1}$ is the highest value, and $R_{\sigma_K}$ is the lowest value). 
We aim to estimate each robot's hidden score from user-supplied rankings via a maximum a posteriori estimation.

\medskip\noindent\textbf{Modeling User Rankings.} 
We adopt the Plackett-Luce ranking model~\cite{plackett1975permutations} to approximate the ranking procedure.
The ranking procedure is probabilistically modeled as an iterative process, where a user first selects their top-ranked robot from a set, according to the Luce choice axiom~\cite{luce1977choice},
\begin{equation}
    P(R_i \mid Q, \phi) = \frac{e^{\phi_\ell(R_i)}}{\sum\limits_{R' \in Q}e^{\phi_\ell(R')}} .
\end{equation}
The top-ranked robot is then removed from the set, and the user repeatedly selects their next top-ranked robot from the remaining set until $Q$ is empty. Following prior work~\cite{dennler2026improving,myers2022learning}, we assume that each robot's underlying perceptual score remains stable throughout the study and that successive choices are conditionally independent given these scores and the remaining set of robots. Intuitively, selecting one robot as the most robot-like does not change how robot-like the participant perceives the remaining robots to be. Under these assumptions, the joint probability of the user's provided ranking can be expressed as
\begin{equation}\label{eq2}
    P(\tilde{Q} \mid Q, \phi) = \prod\limits_{i=1}^K \frac{e^{\phi_\ell(R_{\sigma_i})}}{\sum\limits_{j=i}^{K}e^{\phi_\ell(R_{\sigma_j})}} .
\end{equation}
From this model, we can estimate the latent score $\theta$ for each robot by maximizing the likelihood of the observed rankings.

\medskip\noindent\textbf{Score Estimation.}
We denote our dataset of rankings along each perceptual axis as $\mathcal{D} = \{(Q_t, \tilde{Q}_t)\}_{t=1}^{T}$. We aim to maximize the probability by minimizing the negative log likelihood of Eq.~\ref{eq2}. Because rankings are relative, any constant offset that is applied equally across all theta values results in the same ranking probabilities. To account for this shift invariance, we add a quadratic regularization term to our optimization objective that encourages the thetas to be centered about zero. Our optimization objective becomes:
\begin{equation}\label{eq3}
    \vec{\theta}^*
    = \operatorname*{arg\,min}_{\vec{\theta}}
      \; \sum_{(Q,\tilde{Q}) \in \mathcal{D}} -\log P(\tilde{Q} \mid Q; \vec{\theta})
      \; + \; \lambda \lVert \vec{\theta} \rVert_2^2 ,
\end{equation}
where $\lambda$ is a hyperparameter that trades off on the strength of the regularization.  
The negative log-likelihood is convex in $\vec{\theta}$. The quadratic penalty makes the objective \textit{strongly convex}, which guarantees a unique global minimizer for a given dataset $\mathcal{D}$.
We solve this optimization problem using L-BFGS-B with analytic gradients, initialized with $\vec{\theta} = \vec{0}$ and setting $\lambda=1$. We perform a sensitivity analysis of $\lambda$ in Appendix~\ref{appendix:sensitivity-analysis}. To make the values of this optimization procedure more interpretable to people, we uniformly scale $\vec{\theta}$ so that all entries are between 0 and 100 for our analysis.

\subsection{Social and Functional Perception Ratings}
As part of the ROMO dataset, we expanded the original MUFaSAA dataset to include 35 additional robots. To collect comparable measures of social and functional expectations for these robots, we conducted a second online user study ($N=878$) using the same Likert-scale survey as the original MUFaSAA study~\cite{dennler2023design}. We combined these ratings with the existing MUFaSAA ratings to obtain measures of social and functional expectations for all 201 robots in the ROMO dataset for subsequent analyses. We provide additional details on the study procedure in Appendix \ref{appendix:mufasaa}.
\section{Results}

\subsection{Perceptual Score Evaluation}

First, we evaluate whether our method for computing the score for each robot along each perceptual axis constitutes a good metric. 
We consider two key properties~\cite{dennler2023metric,kimberlin2008validity}: \textit{validity}, the degree to which the metric captures the construct it is intended to measure, and \textit{reliability}, the degree to which repeated application of the procedure yields consistent outcomes.


\medskip\noindent\textbf{Validity.} We operationalize \textit{convergent validity} as the correlation of our score with previously validated metrics that measure the same construct. Of particular interest are the ABOT database's human-likeness measurement~\cite{phillips2018human} and L\"offler et al.'s animal-likeness measurement~\cite{loffler2020uncanny}. We establish validity for human-likeness and animal-likeness by performing a Pearson correlation with these previously established metrics. To assess human-likeness, there were 93 robots that overlapped between our dataset and the ABOT dataset. We found a significant and strong correlation, $r(91)=.88$, $p<.001$, indicating that our human-likeness score is consistent with an established measurement of human-likeness. To assess animal-likeness, there were 20 robots that overlapped between our dataset and L\"offler et al.'s dataset. We found a significant correlation, $r(18)=.67$, $p=.001$, indicating that our animal-likeness score is consistent with previous measurements of animal-likeness.

There have not yet been large-scale studies that have validated machine-likeness or robot-likeness; We therefore examine differences between known groups, referred to as \textit{known-group validity}, to assess the validity of our machine-likeness and robot-likeness scores. 
We used the design metaphors previously collected in the MUFaSAA dataset~\cite{dennler2023design}, restricting this analysis to the 166 robots shared between the MUFaSAA and ROMO datasets. 
To assess machine-likeness, we compared robots whose most frequently named metaphor was machine-like against robots whose top metaphor was not machine-like using a Mann--Whitney U test. We perform a similar process for assessing robot-likeness, and we provide additional details on selecting these metaphors in Appendix~\ref{appendix:group_assignment}. Robots whose top metaphor was machine-like scored significantly higher in machine-likeness (Mdn=55.4) than all other robots (Mdn=48.8), $U=4094$, $p<.001$. Likewise, robots whose top metaphor was a named fictional robot scored significantly higher in robot-likeness (Mdn=71.9) than all other robots (Mdn=63.2), $U=2256$, $p=.002$. Together, these results support validity for both metrics.


\medskip\noindent\textbf{Reliability.} We assessed the reliability of each perceptual axis using a repeated split-half procedure adapted from Parsons et al.~\cite{parsons2019reliability}. We randomly divided the dataset into two halves and independently estimated scores for each robot in each half using~\autoref{eq3}. We then computed the Pearson correlation between the two sets of scores and applied the Spearman--Brown correction~\cite{brown1910some} to account for the reduced sample size of each half. We repeated this procedure 200 times and averaged the corrected correlations. All four perceptual axes exhibited high reliability ($\rho = .908$--$.952$). We report the individual reliability estimates and their corresponding 95\% confidence intervals in~\autoref{tab:reliability} in the appendix.

\subsection{Relationships between Perceptual Axes}
\begin{figure}[t]
    \centering
    \includegraphics[width=\linewidth,alt={A 4-by-4 correlation heatmap comparing Human-likeness, Animal-likeness, Machine-likeness, and Robot-likeness. Diagonal cells show 1.00. Off-diagonal Pearson correlations: Human-likeness and Animal-likeness r = −.52; Human-likeness and Machine-likeness r = −.20; Human-likeness and Robot-likeness r = +.31; Animal-likeness and Machine-likeness r = −.16; Animal-likeness and Robot-likeness r = −.16; Machine-likeness and Robot-likeness r = +.70. Cells are colored red for positive and blue for negative correlations, with asterisks marking significance levels.}]{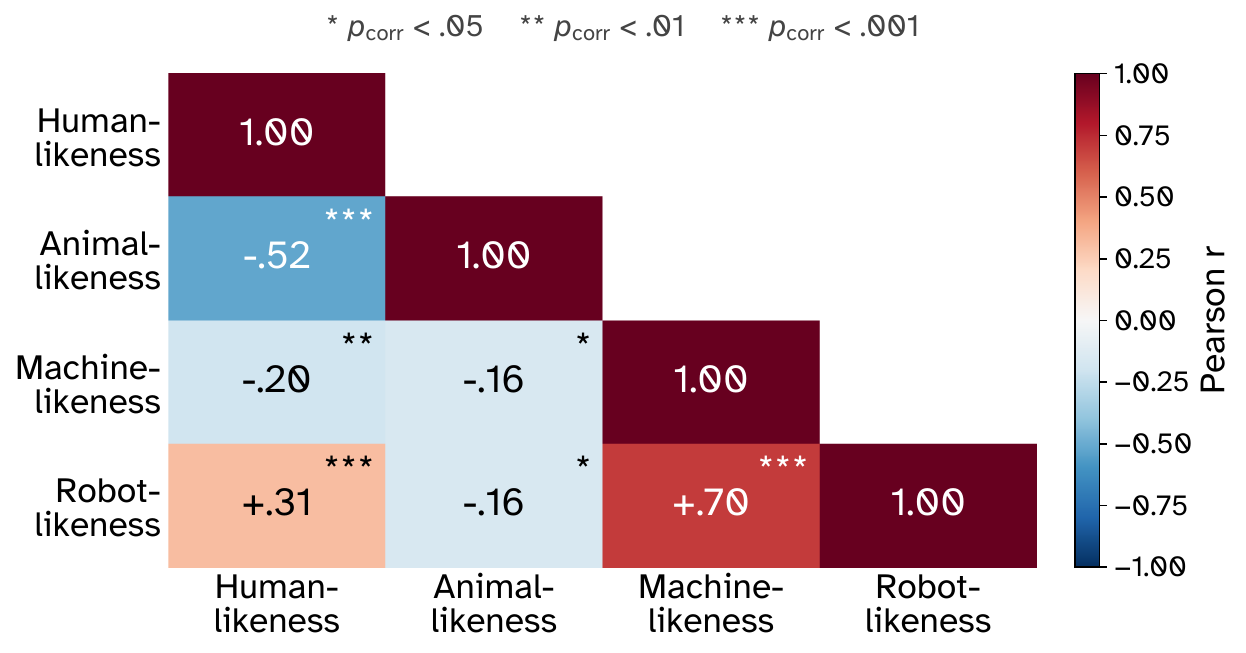}
    \vspace{-1em}
    \caption{Pairwise correlations between morphism metrics. Each cell shows the Pearson correlation between two morphism metrics, with red and blue indicating positive and negative correlations, respectively.}
    \vspace{-1.5em}
    \label{fig:correlations}
\end{figure}

Each robot in our dataset has a separate score for all four perceptual axes. We are interested in understanding the correlations between perceptual axes across the ROMO dataset. These correspondences help us understand how robot-likeness relates to other perceptual qualities of the robots. To establish correspondences between the perceptual axes, we computed pairwise Pearson correlations between the four axes across all 201 robots in the ROMO dataset. The correlation matrix is shown in \autoref{fig:correlations}. We found that all correlations were significant after Benjamini-Hochberg correction.

We found that robot-likeness is strongly correlated with machine-likeness ($r = .70$), and weakly correlated with human-likeness ($r = .31$), indicating that perceived robot-likeness is driven primarily by machine-like qualities while retaining a smaller human-like component. 
We additionally found that human-likeness and animal-likeness are moderately anti-correlated ($r = -.52$). Robots in our dataset that are perceived as more animal-like are typically also perceived as less human-like, suggesting participants treat these as competing rather than complementary perceptions. 

\subsection{Robot-likeness and Robot Attributes}\label{sec:attribute_results}

\begin{figure*}[!bht]
    \includegraphics[width=\linewidth,alt={A heatmap showing Pearson correlations between the four perceptual axes (Human-likeness, Animal-likeness, Machine-likeness, Robot-likeness) and ten robot attributes (Warmth, Competence, Discomfort, Perception, Tactile Interaction, Nonverbal Interaction, Masculine, Feminine, Likeability, Social Role). Key values: Human-likeness correlates strongly with Perception (+.69), Tactile Interaction (+.60), and Nonverbal Interaction (+.69), and moderately with Social Role (+.51). Animal-likeness is negatively correlated with Competence (−.34) and Social Role (−.41). Machine-likeness is negatively correlated with Warmth (−.44) and Feminine (−.30), and positively correlated with Competence (+.40) and Likeability (+.16). Robot-likeness correlates with Competence (+.50), Tactile Interaction (+.52), Likeability (+.19), and Social Role (+.31). Cells are colored red for positive and blue for negative correlations, with asterisks marking significance levels.}]{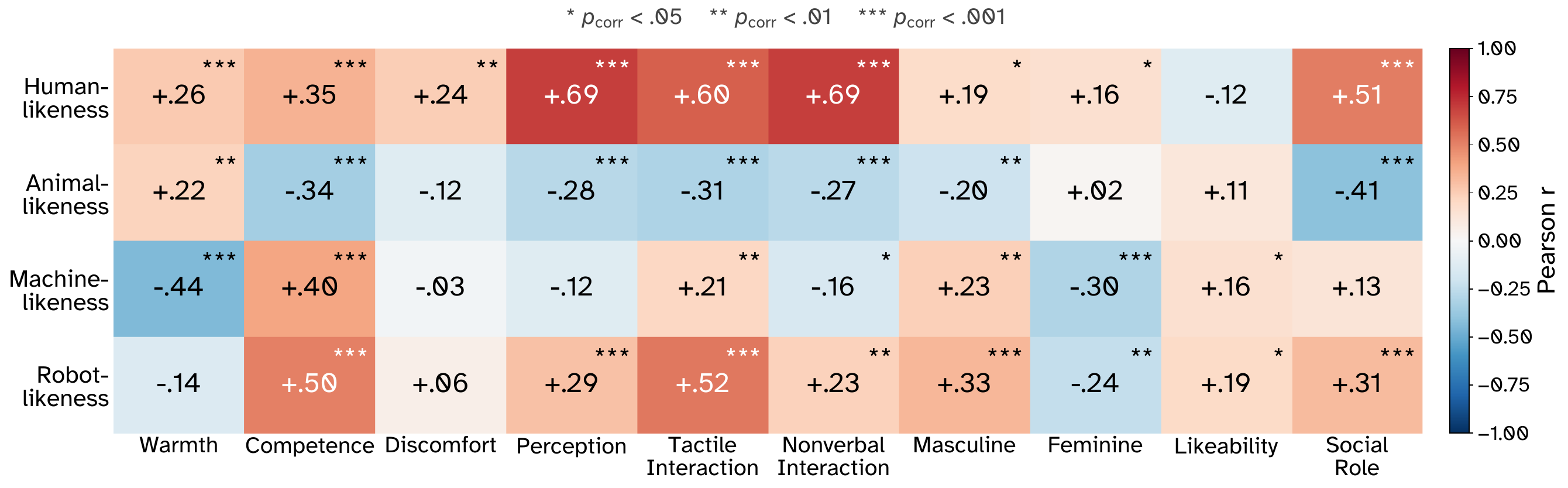}
    \vspace{-1em}
    \caption{Correlations between Robot Perceptual Axes and Robot Attributes. Each cell shows the Pearson correlation between scores on a perceptual axis and scores on a robot attribute. Positive correlations (red) indicate that higher scores on the perceptual axis are associated with higher attribute scores, whereas negative correlations (blue) indicate lower attribute scores. Asterisks denote significance levels after correction for multiple comparisons.}
    \label{fig:expectations}
    \vspace{-1em}
\end{figure*}

Prior work has shown that a robot's appearance shapes perceptions of warmth, competence, and discomfort~\cite{dennler2023design,reeves2020social}, as well as expectations of its functional capabilities~\cite{dennler2023design,loffler2020uncanny}, likeability~\cite{schaefer2012robots,loffler2020uncanny}, gender~\cite{perugia2022shape,roesler2023hu,dennler2025designing}, and social role~\cite{hou2024power,rae2013influence}. However, relatively little is known about how robot-likeness relates to these perceptions and expectations. We therefore examined the correlations between each of our four perceptual axes and these established attributes across all 201 robots. Understanding these relationships can inform the design of novel robots by helping designers align user expectations with intended use cases. Throughout our analyses, we applied the Benjamini--Hochberg procedure to control the false discovery rate. We show the full set of correlations in \autoref{fig:expectations}.



\medskip\noindent\textbf{Social Attributes.} We measured social attributes using the RoSAS scale~\cite{carpinella2017robotic} that evaluates three constructs: warmth, competence, and discomfort. Warmth is related to friendliness and sociability, competence is related to capability and intelligence, and discomfort is related to the sense of uneasiness a person may experience when observing the robot. Human-likeness is the only axis positively associated with all three social constructs, notably increasing perceptions of discomfort.
Animal-likeness is associated with increased warmth but decreased competence, which is best suited for friendly but not functional use cases.
Machine-likeness has the inverse trend of animal-likeness: it is associated with decreased warmth and increased competence, indicating that machine-like designs are expected to be capable but socially cold.
Robot-likeness is the strongest correlate of competence, but has a more neutral relationship with warmth. Robot-likeness thus appears to confer perceived capability without significantly affecting warmth, while additionally avoiding the discomfort that accompanies human-likeness.

\medskip\noindent\textbf{Functional Attributes.} We measured functional attributes with the EmCorp scale~\cite{hoffmann2018peculiarities} that describes robot functional capabilities in terms of three constructs: perception, the robot's apparent ability to sense its environment; tactile interaction, its apparent ability to physically manipulate and make contact with the world; and nonverbal interaction, its apparent ability to communicate through gesture, gaze, and posture. 
Increasing human-likeness of a robot design is associated with a strong increase in expected functional capabilities across all three measures. Animal-likeness is instead associated with decreased functionality across all three constructs.
Machine-likeness is only positively correlated with the robot's propensity for tactile interaction with the world, but has no association with perception or communicating nonverbally. 
Robot-likeness exhibits a weaker version of the human-like profile, with the strongest association for tactile interaction, and weaker but still positive associations for both perception and nonverbal interaction. 
This is notable given that machine-likeness is the strongest morphological correlate of robot-likeness, and suggests that perceived functional capability is carried by human-like rather than machine-like form.

\medskip\noindent\textbf{Gender.} We measure gender perception along two axes of masculinity and femininity, following recommendations from prior work~\cite{perugia2022shape,seaborn2022neither}. Perceived masculinity is significantly related to all four perceptual axes. Human-likeness, machine-likeness, and robot-likeness are all associated with increased masculinity whereas animal-likeness decreases masculinity. Perceived femininity is not significantly positively related with any perceptual axis, but it is significantly negatively correlated with machine-likeness and robot-likeness.
The asymmetry between masculinity and femininity associations indicates that the morphological features of robot- and human-likeness in our dataset are perceived as masculine-coded, whereas femininity was not significantly associated with any of the perceptual axes. This finding is consistent with prior work that found that robots are often stereotyped as masculine~\cite{roesler2023hu,perugia2022shape,parlangeli2023gender}.

\medskip\noindent\textbf{User-Oriented Attributes.} We measure two attributes describing the relationship between a user and a robot: likeability, capturing how appealing the design is to the user~\cite{Bartneck2009}, and social role, capturing whether the robot is expected to occupy a subordinate or superior position relative to the user~\cite{rae2013influence,hou2024power}. 
We found that robot-likeness was correlated with likeability. 
Social role has large differences across the four perceptual axes. 
Human-likeness is the strongest correlation with high social role, followed by robot-likeness. Animal-likeness is negatively associated with social role, and Machine-likeness was unrelated to social role. These results highlight a difference between machine-likeness and robot-likeness. Where machine-likeness has no effect on social role, robot-likeness was positively correlated with social role.

\subsection{Robot-like Features of Robots}
\begin{figure}
    \centering
    \includegraphics[width=.8\linewidth,alt={Eight robot photos split into two columns under headers 'Least robot-like' and 'Most robot-like.' Least robot-like column: Babyloid (score 6, a soft plush baby-like robot), Pleo (14, a plush dinosaur-like robot), Kaspar (17, a realistic child-like android), and Cobalt (25, a black cylindrical robot). Most robot-like column: LYNX (93, a white humanoid robot), Ami (91, a white humanoid robot with a red chest light), Qrio (90, a small silver-and-black humanoid robot in a walking pose), and REEM-B (85, a tall grey humanoid robot).}]{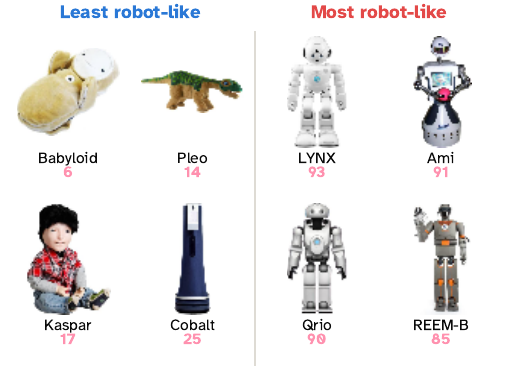}
    \vspace{-2em}
    \caption{Qualitative examples of most and least robot-like robots. The most robot-like robots have a similar visual design, whereas the least robot-like robots are more varied.}
    \vspace{-1.5em}
    \label{fig:qualitative}
\end{figure}

Our robot-likeness score also allows us to quantitatively measure which design features are associated with increased or decreased attributions of robot-likeness. 
To motivate this investigation, we show the most and least robot-like robots in our dataset in \autoref{fig:qualitative}.
Qualitatively, the most robot-like robots share a similar design language that leverages rigid plastic or metal exteriors, visible joints and seams, and an upright articulated body. 
Interestingly, the most robot-like designs share a human-like morphology, suggesting that robot-likeness is not simply the inverse of human-likeness.
On the other hand, the least robot-like robots fall into visually dissimilar groups: 
some are highly realistic androids (e.g., Kaspar or Geminoid DK), some are soft, plush, or zoomorphic designs (e.g., Babyloid or Pleo), and others are designs that are extremely mechanistic and kiosk-like (e.g., UR5 or Cobalt). 
The presence of highly machine-like designs among the least robot-like robots additionally suggests that robot-likeness is not directly synonymous with machine-likeness.

\begin{figure}
    \centering
    \includegraphics[width=.8\linewidth,alt={Horizontal bar chart of binary design features significantly associated with robot-likeness, sorted by effect size. Features that increase robot-likeness (red bars, top to bottom): Hard exterior (+46), Plastic exterior (+33), Can move (+23), High shoulder-waist ratio (+20), Humanoid embodiment (+20), High waist-hip ratio (+17), Mechanical embodiment (+16), High shoulder-hip ratio (+15), Chest (+15), Exposed motors (+16), Sensors (+15), White (+13), Exposed wires (+14), Metal exterior (+12), Silver (+10), Cameras (+9), Grey (+7), Lights (+6). Features that decrease robot-likeness (blue bars, top to bottom): Nose (−10), Irises (−12), Ears (−13), Eyelids (−14), Matte body (−16), Zoomorphic embodiment (−19), Cheeks/blush (−18), Lips (−21), Eyelashes (−24), Rubber/silicone exterior (−35), Hair follicles (−39), Furry (−48).}]{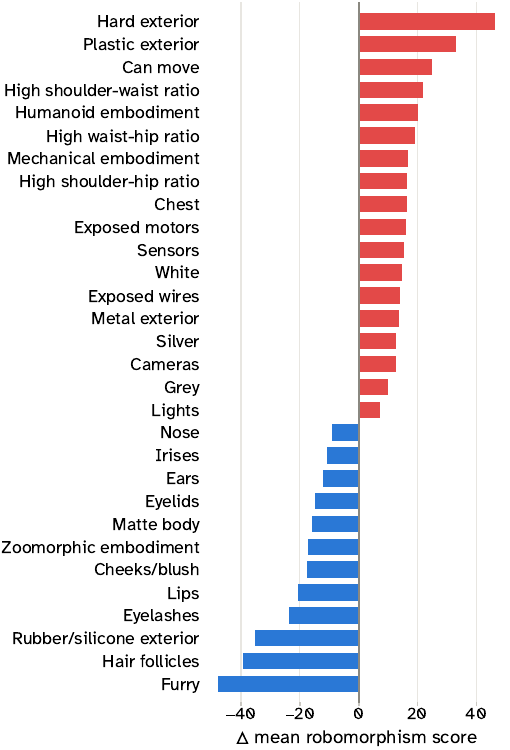}
    \vspace{-1em}
    \caption{Binary design features that are significantly associated with robot-likeness. Red bars denote that adding a feature is associated with an \textit{increase} in robot-likeness; blue bars denote features that \textit{decrease} expected robot-likeness.}
    \label{fig:features}
    \vspace{-1em}
\end{figure}

To identify the specific design features associated with attributions of robot-likeness, we performed an analysis on the low-level design features coded in the MUFaSAA dataset with 23 additional features identified by Correia et al.~\cite{correia2026untangling} and Reeves~\cite{reeves2020social} for each robot. 
We assessed the impact of binary features by splitting robots into groups with and without the given feature. 
We performed a Welch's t-test to determine if the robot-likeness score was different between groups.
We correct for multiple comparisons across 65 tested features using Benjamini-Hochberg FDR control at $p_{corr} < .05$.
\autoref{fig:features} reports the significant binary features, ordered by the difference in mean score between robots.

The features that \textit{increase} robot-likeness are those of rigid, mechanical embodiment. 
A hard exterior is the strongest single predictor ($\Delta = +46$), followed by a plastic exterior ($\Delta = +33$). 
Humanoid embodiment ($\Delta = +20$), mechanical embodiment ($\Delta = +16$), and exposed wires ($\Delta = +14$), motors ($\Delta = +16$), and sensors ($\Delta = +15$) also raise robot-likeness, as do high shoulder-to-waist and waist-to-hip ratios ($\Delta = +17$ and $+15$). These features characterize an upright, human-proportioned frame with a narrow, jointed waist and visible mechanical components.

The features that \textit{decrease} robot-likeness are largely organic surface properties and facial features. Furriness ($\Delta = -48$), hair follicles ($\Delta = -39$), silicone exteriors ($\Delta = -35$), and matte bodies ($\Delta = -16$) produce the largest negative effects, followed by eyelashes ($\Delta = -24$), lips ($\Delta = -21$), and cheeks or blush ($\Delta = -18$). 
Zoomorphic embodiment also reduces robot-likeness ($\Delta = -19$), as do eyelids, ears, irises, and noses, each in the $-10$ to $-16$ range. These features are characteristic of robots whose appearance more closely resembles that of biological organisms.

\section{Discussion}

\subsection{How do we measure the robot-likeness of a robot's design?}

We found that our ranking-based approach provides a valid and reliable method for measuring robot-likeness. We demonstrated convergent validity for human-likeness and animal-likeness, known-group validity for machine-likeness and robot-likeness, and excellent split-half reliability across all four perceptual axes.

The practical appeal of our ranking method is that it asks participants for relative judgements rather than absolute judgements. Deciding which of six robots looks more robot-like is often easier to judge compared to judging whether a single robot warrants a 5 or a 6 on an abstract scale. In particular, this is a risk for robot-likeness: participants may respond ``strongly agree" that a robot appears robot-like for nearly every robot in the ROMO database. Relative judgments instead mitigate central tendency bias, acquiescence bias, and ceiling effects that arise when most stimuli plausibly belong to the category being rated \cite{kinnear2025comparative}. The procedure is also efficient. Each participant completed twelve ranking trials of 18 robots in roughly eight minutes, compared to our Likert-scale survey taking approximately four minutes to provide ratings for one robot. We found that rankings from 248 participants were sufficient to place 201 robots on four separate axes with excellent reliability. One limitation of relative judgments is that the resulting scores are defined with respect to the set of robots being compared, so these scores do not establish absolute endpoints for each perceptual axis. Future work could complement rankings with Likert-scale ratings to contextualize the resulting scores and assess how they relate to absolute judgments.

We highlight the broader value of relative judgment approaches for the HRI community, especially in cases like robot-likeness, where no validated instrument exists. Writing scale items presupposes that the construct has already been articulated precisely enough to be put into words. This assumption does not always hold for emerging measures such as robot-likeness, where the term is used inconsistently across the literature.
For example, in some works robot-likeness refers to the inverse of human-likeness~\cite{eyssel2012activating,driggs2016communicating,bartneck2008like,stafford2014older} and in other communities it is a synonym for machine-likeness~\cite{castro2016effects,parenti2023human}. A ranking procedure avoids the requirement of a precise language-based definition by leveraging intuitive labels that participants can use to compare stimuli. Rankings may therefore be a useful exploratory instrument for emerging constructs. While rankings are not a replacement for a properly validated scale, they offer a way to obtain a reliable, quantitative measurement of a construct early enough to later develop more rigorous definitions. For example, these definitions may be informed by associations between the individual design features and the recovered score of robomorphism.


\subsection{How do existing robots vary in the perceived level of robot-likeness?}
The diversity of robot types in the extremes of the robot-likeness axis is markedly asymmetric. For the most robot-like robots, the designs converge on a recognisable visual language: rigid plastic or metal exteriors, visible joints and seams, and an upright articulated body. The feature-level results describe the same prototype from the other direction, with a hard exterior the strongest positive predictor, followed by the ability to locomote and a humanoid embodiment with human-like body proportions. The least robot-like robots, by contrast, had designs that diverged from each other. These robots fell into visually dissimilar groups such as highly realistic androids, soft or plush zoomorphic designs, and highly mechanical tool-like designs. Our results found that there were few ways that a robot could be robot-like, but there were many different ways that a robot may not be interpreted as robot-like.

The correlations between axes make the composition of robot-likeness explicit. Robot-likeness is most strongly associated with machine-likeness, but it is also positively associated with human-likeness and weakly negatively with animal-likeness. Perceived robot-likeness is thus driven primarily by mechanical qualities while retaining a smaller but reliable human-like component. Such a composition also matches the feature-level pattern, where a general humanoid embodiment raises robot-likeness while specific human facial features such as eyelashes, lips, and cheeks lower it. Robots are read as most robot-like when they adopt a vaguely humanoid morphology without resembling humans too strongly.

The relationships among the perceptual axes highlight the conceptual ambiguity we identified at the outset. Robot-likeness is not directly the inverse of human-likeness: the two are positively, not negatively, correlated, replicating at scale the counterintuitive result reported by Schaefer et al., who found that images with greater anthropomorphic properties were classified as more robotic \cite{schaefer2012robots}. Nor is robot-likeness simply a synonym for machine-likeness. While these two axes are correlated, they differ in how people form social expectations around them. Machine-likeness was the strongest negative correlate of warmth and is unrelated to social role, whereas robot-likeness is neutral with respect to warmth and positively associated with both likeability and social role. Of the two, machine-likeness rather than robot-likeness behaves more closely to the inverse of human-likeness when assessing social expectations of robot designs. Treating the terms interchangeably therefore conflates two constructs that diverge precisely where social perception is concerned.

\subsection{What are the perceptual qualities associated with robot-like design?}
Based on our empirical data, the four perceptual axes carry distinct expectations. Our metrics for human-likeness, animal-likeness, and machine-likeness replicated some results identified in prior work~\cite{dennler2023design,wzietek2024imagination}: increasingly human-like robots were associated with increased functional expectations, increased warmth, increased competence, and increased discomfort representing the highest expectations among all robots; increasingly zoomorphic robots were associated with increased warmth, but decreased competence, and decreased functional expectations, representing robots that are well-suited for companion applications; increasingly machine-like robots were instead associated with decreased warmth, increased competence, an increased functional expectation of tactile interaction with the world, but decreased expectation of non-verbal interaction, reflective of industrial or other non-interactive applications.

We found that robot-likeness is distinct from these three axes. It was the strongest correlate of competence in our data, and it raises expected functional capability across all three EmCorp constructs, yet it was not negatively associated with discomfort as human-likeness is nor was it negatively associated with warmth as machine-likeness was. In other words, a robot-like design appears to signal capability without the negative social perceptions that the two most similar axes impose. Given that machine-likeness is the most similar perceptual axis of robot-likeness, this dissociation is important because robot-likeness provides designers with a different design heuristic  that indicates functionality without sacrificing warmth.

Interestingly, robot-likeness and machine-likeness were the only axes we studied that were significantly associated with likeability. The effect was modest, and it should not be overstated considering it was measured from static images, but its significance is informative for designers of robot systems. Robot design has often favored human-like or zoomorphic appearance over mechanical appearance, motivated by evidence that anthropomorphic and zoomorphic robots are rated as more likeable than machine-like ones \cite{duffy2003anthropomorphism,rosenthal2014how}.
Our data finds instead that leaning into robot-likeness rather than avoiding it can increase overall appeal.

Together, these profiles suggest concrete matches between design heuristic and application. Where a robot must be read as capable and must also be approached and used comfortably by non-expert users (e.g., warehouse and logistics robots that share space with workers, delivery and guidance robots in public settings, service robots in retail or healthcare support roles), a robot-like design offers competence, high functional expectations, and a non-subordinate social role without the unease of a human-like face. Where the deployment domain requires communicative expectation, as in tutoring, reception, or therapeutic interaction, human-likeness remains the stronger choice, provided the negative effects of increased discomfort are accepted and managed. Where the goal is companionship or emotional support rather than task performance, animal-likeness supplies warmth while deliberately lowering capability expectations, which may be desirable when overestimation would lead to disappointment. Purely machine-like design remains appropriate where social perception is largely irrelevant (e.g., caged industrial setting), but our results suggest it is a poor choice wherever a robot will be approached by people.

\subsection{Limitations and Future Work} 
This work is limited in several ways. First, the dimensions we derive are relative to the composition of our robot dataset; assessing new robots requires ranking them against this existing set rather than against an absolute scale, and the dimensions may shift as the dataset grows. Although we expanded the MUFaSAA dataset to include a broader range of robot embodiments, our dataset does not exhaustively represent the diversity of existing robot designs. Second, our findings are correlational, identifying patterns across existing robots rather than establishing causal relationships between mechanical features and perception; future work can test these relationships experimentally by systematically manipulating individual features. Finally, our data come from an online study using static images, whereas real-world perceptions of robots develop over time and through movement; embodied interactions over longer time scales remain an important future direction.
\section{Conclusion}
This paper set out to ask what robot-like design is. Our answer is that robot-likeness is a coherent and measurable property of a robot's form. A hard exterior and the capability to move are the strongest contributors, while organic surface properties such as fur most sharply reduce robot-likeness. It is therefore neither the inverse of human-likeness nor a synonym for machine-likeness, as the literature suggests: it correlates positively with both, though strongly with the latter. Arriving at this answer required measuring a construct for which no validated instrument exists, which we did by recovering continuous scores from relative rankings. The approach proved both reliable and convergent with established rating-based measures. Treating robot-likeness as a design heuristic in its own right also has consequences for design practice, since it was the only one of the four heuristics we examined that raised perceived competence and expected functionality without raising discomfort or lowering warmth. We release the scores for all 201 robots in the public ROMO dataset, together with the ranking procedure used to obtain them, so that robot-likeness can be measured, compared, and designed for in the HRI community.

\begin{acks}
F.~Correia was funded by FCT through 10.54499/2024.14234.CMU, 2022.00816.CEECIND/CP1713/CT0013, 10.54499/LA/P/0083/2020, and UID/50009/2025.
\end{acks}



\newpage
\bibliographystyle{ACM-Reference-Format}
\bibliography{references}

\newpage

\appendix
\newpage
~
\newpage

\section{Extended Data Collection Details}

Here we report the additional details of all human-subject studies that we conducted. 

\subsection{Ranking Study}\label{appendix:ranking}

The ranking study from \autoref{sec:user_study} collected rankings of robots along four axes: human-likeness, animal-likeness, machine-likeness, and robot-likeness. Our specific interface implementation details are described below.

\medskip\noindent\textbf{Tutorial.} Before any robot was shown, participants completed a guided tutorial that introduced each interaction in turn: ``Click any tile to preview it in full size.", ``Click anywhere to close the preview.", ``Drag a tile onto the ranking bar below.", ``Drag a second tile onto the ranking bar.", and ``Now drag a tile already on the bar to reposition it." Participants then completed a practice ranking with a verifiable correct answer, using five tiles bearing randomly drawn numbers between 1 and 100: ``Place all remaining tiles left to right from smallest to largest, then click Next. Only horizontal position matters." Submitting an incorrect ordering returned ``Not quite! Make sure the tiles are arranged from smallest to largest, left to right." and participants could not proceed until the ordering was correct, so every participant demonstrated both that they could operate the interface and that they understood its left-to-right semantics before contributing data.

\medskip\noindent\textbf{Ranking Questions.}
Each ranking page presented six robot images above a single horizontal spectrum. The instruction named the axis directly: ``Drag each robot onto the spectrum to indicate how \emph{X} it appears to you.", with the spectrum anchored ``Least \emph{X}" at the left end and ``Most \emph{X}" at the right, where \emph{X} was ``human-like" for human-likeness, ``animal-like" for animal-likeness, ``machine-like" for machine-likeness, and ``robot-like" for robot-likeness. Participants were told that only horizontal position mattered, and placement was continuous rather than snapped to slots, so the recorded position of each robot was its fractional location along the spectrum. Because placement was continuous and unconstrained, two robots could be placed at the same position; participants did so on 0.7\% of pages (21 of 2,964), and those placements were treated as ties.

\medskip\noindent\textbf{Robot Sampling.} Each participant ranked 18 distinct robots, drawn as three sets of six. Robots were sampled without replacement from a softmax over the negative number of times a robot had previously been shown, which biases selection toward under-exposed robots and counterbalances exposure across the dataset. Exposure counts were incremented when a set was assigned rather than when a session was completed, so that participants starting at the same time did not all sample against the same stale counts.

\medskip\noindent\textbf{Stimuli.} Each robot was shown as a composite image presenting two views of the robot alongside a silhouette of an adult or a hand annotated with its real-world size (for example, ``Adult 170 cm"), so participants had a physical scale reference available for every robot rather than judging the images alone.

\subsubsection{Demographic Questions.}
The demographic page was headed ``About You". Participants entered their \textbf{age} as a number, and reported \textbf{gender} in response to ``Gender (select all that apply)" by selecting any of ``Woman", ``Man", ``Non-binary / gender non-conforming", ``Prefer to self-describe" with an accompanying free-text field, and ``Prefer not to say". \textbf{Education} was collected as ``Highest level of education completed", with the options ``No School Leaving Certificate", ``High school diploma or equivalent", ``Bachelor's degree", ``Master's degree", and ``Doctoral or Professional degree".

\medskip\noindent\textbf{Robot Familiarity.} Familiarity was collected under the heading ``Robot Familiarity", preceded by ``Rate how often the following statements apply to you." Each of the following eight statements was rated from 1 to 7 with endpoints of the scale corresponding to ``Never" and ``Always": ``I have seen robots before, e.g., in the media."; ``I have had the opportunity to gain experience with real robots."; ``I have taken part in similar studies with or about robots."; ``I have programmed robots."; ``I have contributed to the development of a robot."; ``My studies have been related to robotics."; ``My work projects have been related to robotics."; and ``I have consulted scientific and technical content related to robotics."

\subsection{Social and Functional Expectations Study}\label{appendix:mufasaa}
\begin{figure}[h]
    \centering
    \includegraphics[width=\linewidth, alt={A survey interface showing a robot on the right side. On the left side are several sliders that range from Strongly Disagree to Strongly Agree. Each slider has a heading with an adjective describing the robot.}]{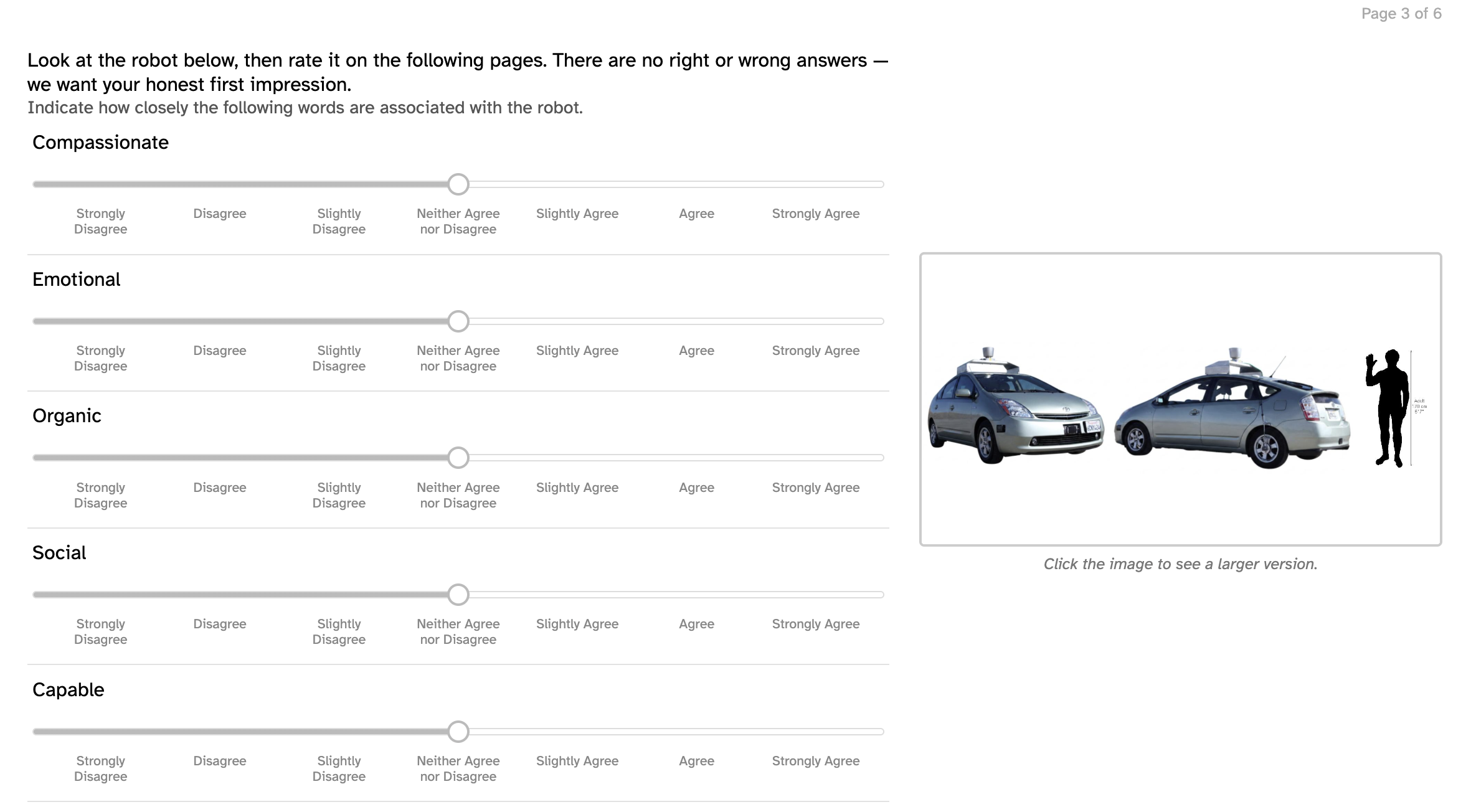}
    \caption{Perception survey interface. Participants viewed a particular robot and answered questions about their social and functional expectations of that robot.}
    \label{fig:perception_survey}
\end{figure}

In section \autoref{sec:attribute_results}, we extended the MUFaSAA social and functional attribute ratings to the 35 additional robots we included in our full dataset. To collect these ratings, we conducted a survey hosted on firebase, where participants viewed a robot, and answered a series of questions about the robot. The example interface is shown in \autoref{fig:perception_survey}.
The questions that participants answered fell into two types: social perception and functional perception.

\subsubsection{Social Perception Questions.} 
The social perception page of the survey implemented the RoSAS scale, and semantic differential scales assessing likeability, role, and identity closeness.

\medskip\noindent\textbf{RoSAS Scale.} The RoSAS scale questions were rated from -3 to +3 with endpoints of the scale corresponding to ``Strongly Disagree" and ``Strongly Agree". Each question was preceded by ``Indicate how closely the following words are associated with the robot." 
\textbf{Warmth} was calculated as the average rating for the words ``Compassionate", ``Emotional", ``Organic", and ``Social". 
\textbf{Competence} was calculated as the average rating for the words ``Capable", ``Competent", ``Interactive", and ``Responsive". 
\textbf{Discomfort} was calculated as the average rating for the words ``Aggressive", ``Awkward", ``Scary", and ``Strange". The same set of Likert items also included the words ``Masculine" and ``Feminine", which were each recorded as their own single-item measure rather than averaged into a subscale. 
We did not show subscale membership to participants. The participants saw only the individual words.

\medskip\noindent\textbf{Semantic Differential Scales.} The remaining three social questions of social role, identity closeness, and likeability were each rated on a single scale from 1 to 9. 
\textbf{Role} was measured by ``How would you describe the robot's role relative to you?" with end points of ``A subordinate" through a midpoint of ``A peer" to ``A superior". 
\textbf{Identity closeness} was measured by ``How much do you identify with this robot?" with end points of ``Not at all like me" to ``Exactly like me". 
\textbf{Likeability} was measured by ``How much do you like this robot?" with end points of ``Strongly dislike" to ``Strongly like".

\subsubsection{Functional Perception Questions.}
The functional perception page of the survey implemented the EmCorp scale,
semantic differential scales assessing ambiguity and atypicality, and an
open-ended question about expected tasks.

\medskip\noindent\textbf{EmCorp Scale.} The EmCorp scale questions were rated from -3 to +3 on the same labelled agreement scale used for RoSAS. Each question was preceded by ``Indicate how much you agree that this robot\ldots", and each item completed that stem. 
\textbf{Nonverbal interaction} was calculated as the average rating for ``is unrestricted in its actions", ``is unrestricted in its movements", ``is unrestricted in its facial expression", and ``is unrestricted in its gestures". 
\textbf{Perception and interpretation} was calculated as the average rating for ``is able to react to the same environmental stimuli as I do", ``is able to recognize emotions", ``is able to perceive what I perceive", and ``is able to understand my behavior".
\textbf{Tactile interaction and mobility} was calculated as the average rating for ``is able to autonomously navigate in space", ``is able to move toward me", ``is able to touch objects", and ``is able to carry objects".

\medskip\noindent\textbf{Semantic Differential Scales.}\label{appendix:demographics} The two remaining functional measurements were each rated on a single scale from 1 to 9. 
\textbf{Ambiguity} was preceded by ``How easy is it to place this robot in a single category (e.g.\ `humanoid', `vacuum', `drone')?" and was displayed with end points from ``Hard to categorize" to ``Easy to categorize". 
\textbf{Atypicality} was preceded by ``How typical is this robot's design of other robots in its category?" and was displayed with end points from ``Very atypical" to ``Very typical". 

\medskip\noindent\textbf{Expected Tasks.} Participants were finally asked
``List 2-5 tasks or jobs you would expect this robot to be able to do.",
entering between two and five free-text responses.

\subsubsection{Demographics Questions.} The perception study used the exact same demographics questions as in the ranking study, described in \autoref{appendix:demographics}.

\subsubsection{Recruited Participants.} We collected perception data from 878 participants who were recruited through the Prolific crowdsourcing platform. Participants were required to be older than 18 years old, have normal or corrected to normal vision, be proficient in English, and achieve a past approval rating of 100\% on the Prolific platform. No participants were excluded from analysis, resulting in 388 women, 484 men, 5 nonbinary participants, 3 who preferred to self-describe, and 5 who preferred not to report their gender; because gender was collected as a multiple-selection question, these counts sum to more than the number of participants. Reported ages ranged from 18--78 (median 30) years old. Participants were compensated with 0.75 GBP for the approximately 5-minute study, of which a median of 3.9 minutes was spent on the two rating pages themselves. This study was approved by an Institutional Review Board (name withheld for anonymity).

\section{Extended Analyses}

In these sections we discuss additional details to justify several technical choices made throughout the paper to support reproducibility.

\begin{table}[t]
\centering
\caption{Reliability values for each perceptual axis. 
}
\label{tab:reliability}
\begin{tabular}{lcc}
\toprule
Metric & $\rho$ (corrected) & $\rho$ 95\% CI \\
\midrule
Human-likeness   & .952 & [.943, .961] \\
Animal-likeness  & .915 & [.896, .931] \\
Machine-likeness & .908 & [.888, .925] \\
Robot-likeness   & .927 & [.912, .941] \\
\bottomrule
\end{tabular}
\vspace{-1.5em}
\end{table}

\subsection{Additional Reliability Results}
\autoref{tab:reliability} reports the split-half reliability estimates for each of the four perceptual axes. All four axes exhibited high reliability ($\rho > .90$), with human-likeness exhibiting the highest reliability ($\rho = .952$) and machine-likeness exhibiting the lowest ($\rho = .908$). These results suggest that the relative placement of robots along each perceptual axis is consistent across random subsets of the data.

\begin{figure}[t!]
    \centering
    \includegraphics[width=\linewidth, alt={Two line charts. The top line chart shows spearman rho on the y-axis ranging from .9 to 1.0, and value for the regularization coefficent on the x-axis, ranging from .01 to 100. The different color lines indicate different perceptual axes. The chart shows a line that is close to 1 for all x values, indicating that choice of hyperparamter does not significantly affect results. The bottom chart shows mean score shift on the y-axis and regularization coefficient on the x-axis. The lines show a v-shape around 1, but for values near 1, the mean shift is less than 5 points, at the lowest end (x=.01), mean score shift is 10, and at the highest end (x=100), mean score shift is 20.}]{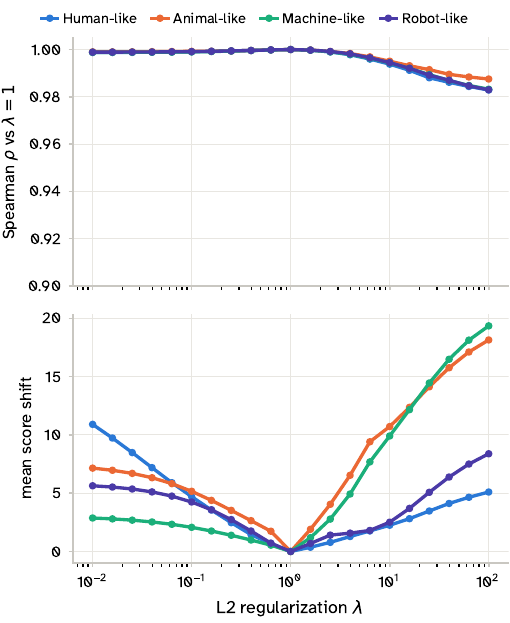}
    \caption{Sensitivity analysis. We tested different hyperparameter values for our regularization coefficient $\lambda$. We found that overall ranking was very similar (Spearman $\rho>.9$ for all values of $\lambda$ across all perceptual axes).}
    \label{fig:sensitivity}
\end{figure}

\subsection{Hyperparameter Sensitivity Analysis}
\label{appendix:sensitivity-analysis}
Our score calculations for all perceptual axes rely on fitting a Placket-Luce model to the observed observations, using a hyperparameter $\lambda$. In our paper, we set this value to $\lambda=1$, but we aim to show that our results are not sensitive to the choice of $\lambda$. To do this, we perform a sensitivity analysis, where we first compute the scores for each perceptual axis using $\lambda=1$. We then re-compute the scores by varying $\lambda$ across 21 log-spaced values from $.01$ to $100$. For each recomputation, we examine the Spearman correlation between the resulting scores and those obtained at $\lambda=1$, together with the mean absolute change in score, with the results shown in \autoref{fig:sensitivity}. We find that the relative ordering of all robots is nearly unchanged across the full range ($\rho > .98$ for every axis).

We additionally calculated the mean absolute error in recomputed values, compared to values at $\lambda=1$. We found that near $\lambda=1$ the scores themselves also move by less than two points

\subsection{Validity Calculations}
We measured validity for machine-likeness and robot-likeness against the design metaphors collected in the MUFaSAA dataset. In that dataset, participants described each robot by naming the metaphor that robot's design evoked, and the three most frequently named metaphors for each robot were retained. Each distinct metaphor was then labelled by the original authors as \textsc{humanoid}, \textsc{animal}, or \textsc{object}. Because the metaphors were elicited from different participants, for a different purpose, and without reference to any of our scales, agreement between them and our scores is evidence that our metrics capture what their names claim.

\medskip\noindent\textbf{Assigning Robots to Groups.}\label{appendix:group_assignment} We assigned each robot to a single group using its \emph{most frequently named} metaphor, so that the machine-like and robot-like groups are mutually exclusive and the two validity checks test different sets of robots. The top metaphor partitions all 166 MUFaSAA robots: 61 are humanoid, 29 animal, 53 object, and 23 a named robot.

\medskip\noindent\textbf{Machine-like Metaphors.} Of the 199
distinct metaphors in the dataset, 107 metaphors carry a machine-like label --- for example ``a vacuum cleaner", ``a tablet", ``an office chair", and ``a trashcan".

\medskip\noindent\textbf{Robot-like Metaphors.} MUFaSAA did not have pre-labeled robot metaphors, however, several metaphors collected in that dataset referred to robots from popular culture. Some examples were Asimo, BB-8, C-3PO, Baymax, WALL-E, EVE, Johnny~5, R2-D2, RoboCop, the Terminator, a Dalek, a Transformer, a storm trooper, K9, Goddard, and Rosey the Robot. Robots from popular culture were represented by 19 of the 199 metaphors.

\subsection{Full analysis of the Part-level effects}

\subsubsection{Coding Procedure.} We characterized each robot along 63 binary, ordinal, and categorical design features. Forty of these were inherited from the MUFaSAA dataset~\cite{dennler2023design}, and we reused its published definitions unchanged so that our codings remain compatible with theirs. We authored definitions for the remaining 23 features, which capture material, sensing, and colour properties that MUFaSAA did not record.

Two authors then coded the robots independently. Coverage differs by feature because we reused some feature codes from the MUFaSAA dataset. Two authors coded the 23 features we added for all 201 robots in the full ROMO dataset, whereas the 40 inherited features were coded by two authors only for the 35 new robots. The remaining 166 robots used MUFaSAA's previously published codings. This first pass produced agreement on 89.0\% of the 6,023 double-coded robot-feature cells.

Annotators then reviewed every disagreement against the robot's image, deciding each case and recording the outcome. Where a disagreement revealed that a definition was ambiguous, the definition was revised and the annotators re-coded the affected feature. After this round, agreement rose to 99.4\% of cells. The codings reported in Tables~\ref{tab:features-binary-1}--\ref{tab:features-categorical} are the result of this process.

\medskip\noindent\textbf{Reported Statistics.} We report Cohen's $\kappa$ between the two annotators' final codings. The $\kappa$ values reflect all 201 robots for the features we added, and only the 35 newly included robots for the features inherited from MUFaSAA. We write n/a where $\kappa$ is undefined, which occurs when both authors assigned the same single label to every robot in that subset, for example, no robot in our dataset had the ``red eyes" feature. We write --- for features that were not author-coded at all, namely the height, weight, year, and country of origin recorded in MUFaSAA's metadata, which were directly collected from the IEEE Robots Guide page.

\newpage

\begin{table}[h]
\centering
\setlength{\tabcolsep}{2pt}
\small
\caption{Binary robot features tested against the robomorphism score (Welch's $t$), ordered by effect. $n$ is present/absent; $\Delta$ is the difference in mean robomorphism score (present $-$ absent). \textbf{*}~significant at Benjamini--Hochberg FDR $p_{corr} < 0.05$. $\kappa$ is Cohen's kappa between the two raters' final codings.}
\label{tab:features-binary-1}
\begin{tabular}{p{0.45\columnwidth}rrrrr}
\toprule
Feature                   &    $n$ & $\Delta$ &     $p$ &         $p_{corr}$ & $\kappa$ \\
\midrule
Hard exterior             & 181/20 &  $+46.2$ & $<$.001 & $<$.001~\textbf{*} &     1.00 \\
Plastic exterior          & 172/29 &  $+33.1$ & $<$.001 & $<$.001~\textbf{*} &     0.94 \\
Can move                  & 143/58 &  $+25.0$ & $<$.001 & $<$.001~\textbf{*} &     1.00 \\
High shoulder-waist ratio & 39/162 &  $+21.8$ & $<$.001 & $<$.001~\textbf{*} &     0.91 \\
Humanoid embodiment       & 120/81 &  $+20.0$ & $<$.001 & $<$.001~\textbf{*} &     1.00 \\
High waist-hip ratio      & 27/174 &  $+19.2$ & $<$.001 & $<$.001~\textbf{*} &     1.00 \\
Mechanical embodiment     & 129/72 &  $+16.6$ & $<$.001 & $<$.001~\textbf{*} &     1.00 \\
High shoulder-hip ratio   & 17/184 &  $+16.5$ & $<$.001 &    .001~\textbf{*} &     1.00 \\
Chest                     & 155/46 &  $+16.5$ & $<$.001 & $<$.001~\textbf{*} &     1.00 \\
Exposed motors            & 25/176 &  $+16.2$ & $<$.001 & $<$.001~\textbf{*} &     0.98 \\
Sensors                   & 98/103 &  $+15.4$ & $<$.001 & $<$.001~\textbf{*} &     0.97 \\
White                     & 129/72 &  $+14.8$ & $<$.001 & $<$.001~\textbf{*} &     1.00 \\
Exposed wires             & 29/172 &  $+14.1$ & $<$.001 & $<$.001~\textbf{*} &     1.00 \\
Metal exterior            & 39/162 &  $+13.8$ & $<$.001 & $<$.001~\textbf{*} &     0.98 \\
Silver                    & 52/149 &  $+12.8$ & $<$.001 & $<$.001~\textbf{*} &     1.00 \\
Cameras                   & 84/117 &  $+12.6$ & $<$.001 & $<$.001~\textbf{*} &     0.94 \\
Grey                      & 89/112 &   $+9.9$ &    .001 &    .003~\textbf{*} &     0.97 \\
Lights                    & 51/150 &   $+7.3$ &    .019 &    .036~\textbf{*} &     0.97 \\
Bipedal                   & 43/158 &   $+7.2$ &    .096 &               .144 &     1.00 \\
Mechanical face           & 26/175 &   $+6.6$ &    .102 &               .147 &     0.00 \\
Digital presentation      & 80/121 &   $+6.1$ &    .041 &               .072 &     0.95 \\
Industry                  & 135/66 &   $+4.7$ &    .216 &               .298 &     1.00 \\
Mechanical hair           & 11/189 &   $+4.6$ &    .443 &               .533 &     1.00 \\
Buttons                   & 17/184 &   $+4.2$ &    .352 &               .432 &     0.97 \\
Treads                    &  5/195 &   $+3.8$ &    .632 &               .708 &     1.00 \\
Screen face               & 60/141 &   $+3.8$ &    .221 &               .299 &     1.00 \\
Black                     & 90/111 &   $+3.2$ &    .288 &               .367 &     1.00 \\
Mechanical spline lips    &  7/194 &   $+1.7$ &    .851 &               .908 &      n/a \\
Does it ride on something & 84/117 &   $+1.5$ &    .629 &               .708 &     1.00 \\
Storage                   &  8/193 &   $+1.2$ &    .879 &               .922 &     1.00 \\
Pupils                    & 111/90 &   $+0.6$ &    .852 &               .908 &     1.00 \\
Symmetric embodiment      & 187/14 &   $+0.4$ &    .936 &               .950 &     1.00 \\
Static face               & 111/90 &   $+0.3$ &    .917 &               .946 &     1.00 \\
Blue                      & 33/168 &   $-0.2$ &    .968 &               .968 &     0.98 \\
Green                     &  9/192 &   $-4.7$ &    .611 &               .708 &     1.00 \\
Low shoulder-hip ratio    & 49/152 &   $-5.1$ &    .149 &               .211 &      n/a \\
Toy/doll/child            & 59/142 &   $-5.7$ &    .098 &               .144 &     1.00 \\
Mouth                     & 87/114 &   $-6.0$ &    .062 &               .105 &     1.00 \\
Quadruped                 & 11/190 &   $-6.5$ &    .288 &               .367 &     1.00 \\
Eyebrows                  & 45/156 &   $-7.1$ &    .092 &               .142 &     1.00 \\
Nose                      & 53/148 &   $-9.1$ &    .020 &    .037~\textbf{*} &     1.00 \\
Irises                    & 58/143 &  $-10.7$ &    .006 &    .011~\textbf{*} &     1.00 \\
Ears                      & 48/153 &  $-12.0$ &    .002 &    .004~\textbf{*} &     1.00 \\
Eyelids                   & 49/152 &  $-15.0$ & $<$.001 &    .001~\textbf{*} &     1.00 \\
Matte body                & 82/119 &  $-15.9$ & $<$.001 & $<$.001~\textbf{*} &     0.92 \\
Zoomorphic embodiment     & 44/157 &  $-17.2$ & $<$.001 & $<$.001~\textbf{*} &     1.00 \\
Cheeks/blush              & 32/169 &  $-17.5$ &    .001 &    .003~\textbf{*} &     1.00 \\
Lips                      & 27/174 &  $-20.5$ & $<$.001 & $<$.001~\textbf{*} &     1.00 \\
Eyelashes                 & 20/181 &  $-23.8$ & $<$.001 &    .002~\textbf{*} &      n/a \\
Rubber/silicone exterior  & 18/183 &  $-35.3$ & $<$.001 & $<$.001~\textbf{*} &     0.97 \\
Hair follicles            & 11/189 &  $-39.2$ & $<$.001 & $<$.001~\textbf{*} &      n/a \\
Furry                     &  8/192 &  $-47.8$ & $<$.001 & $<$.001~\textbf{*} &     1.00 \\
\bottomrule
\end{tabular}
\end{table}

\begin{table}[h]
\centering
\setlength{\tabcolsep}{3pt}
\caption{Ordinal and continuous robot features tested against the robomorphism score. \textbf{*}~significant at Benjamini--Hochberg FDR $p_{corr} < 0.05$. $\kappa$ is Cohen's kappa between the two raters' final codings.}
\label{tab:features-ordinal}
\begin{tabular}{p{0.40\columnwidth}rrrrr}
\toprule
Feature               & $n$ &  Effect &     $p$ &         $p_{corr}$ & $\kappa$ \\
\midrule
\multicolumn{5}{l}{\emph{Counts --- Spearman's $\rho$}} \\
Number of grippers    & 201 & $+0.45$ & $<$.001 & $<$.001~\textbf{*} &     1.00 \\
Number of arms        & 201 & $+0.45$ & $<$.001 & $<$.001~\textbf{*} &     1.00 \\
Number of wheels      & 201 & $+0.38$ & $<$.001 & $<$.001~\textbf{*} &     1.00 \\
Number of eyes        & 201 & $+0.12$ &    .083 &               .131 &     0.92 \\
Number of feet        & 201 & $+0.04$ &    .534 &               .631 &     1.00 \\
Number of legs        & 201 & $+0.01$ &    .845 &               .908 &     1.00 \\
\multicolumn{5}{l}{\emph{Continuous --- Spearman's $\rho$}} \\
Height                & 166 & $+0.47$ & $<$.001 & $<$.001~\textbf{*} &      --- \\
Weight                & 117 & $+0.40$ & $<$.001 & $<$.001~\textbf{*} &      --- \\
Year                  & 166 & $-0.09$ &    .274 &               .364 &      --- \\
\bottomrule
\end{tabular}
\end{table}

\begin{table}[h]
\centering
\setlength{\tabcolsep}{3pt}
\caption{Nominal and ordinal categorical robot features tested against the robomorphism score. We perform a Kruskal--Wallis test across levels, so there is no signed effect size. \textbf{*}~significant at Benjamini--Hochberg FDR $p_{corr} < 0.05$. $\kappa$ is Cohen's kappa between the two raters' final codings.}
\label{tab:features-categorical}
\begin{tabular}{p{0.40\columnwidth}rrrrr}
\toprule
Feature               & $n$ &   $H$ &     $p$ &         $p_{corr}$ & $\kappa$ \\
\midrule
\multicolumn{6}{l}{\emph{Nominal levels}} \\
Most prominent color  & 182 & 43.83 & $<$.001 & $<$.001~\textbf{*} &     1.00 \\
Country of origin     & 154 & 16.25 &    .298 &               .373 &      --- \\
\multicolumn{6}{l}{\emph{Ordered levels}} \\
Eye placement         & 200 &  8.44 &    .077 &               .127 &     0.85 \\
Distance between eyes & 200 &  8.39 &    .078 &               .127 &     0.93 \\
\bottomrule
\end{tabular}
\end{table}

\end{document}